\documentclass[letterpaper,journal]{IEEEtran}
\usepackage{amsmath,amssymb,booktabs,graphicx,url,balance,xcolor,multirow,makecell,pifont}
\usepackage[nocompress]{cite}
\usepackage{stfloats}
\usepackage[left=1in,right=1in,top=1in,bottom=1.04in]{geometry}
\definecolor{rankred}{HTML}{C62828}
\definecolor{rankgreen}{HTML}{1B7A3E}
\definecolor{rankblue}{HTML}{1565C0}
\newcommand{\rankone}[1]{\textcolor{rankred}{\textbf{#1}}}
\newcommand{\ranktwo}[1]{\textcolor{rankgreen}{\textbf{#1}}}
\newcommand{\rankthree}[1]{\textcolor{rankblue}{\textbf{#1}}}

\newcommand{\method}{PGFDet}

\begin{document}
\bstctlcite{IEEErefcontrol}

\title{PGFDet: Native Polar-Domain Geometric Fusion for Underwater RGB--Sonar Object Detection}
\author{Yi~Xu%
\thanks{Yi Xu is with the State Key Laboratory for Novel Software Technology, Nanjing University, Nanjing, 210008, Jiangsu, China (e-mail: yxu1025@smail.nju.edu.cn).}}
\markboth{}{\method}
\maketitle
\pagestyle{empty}\thispagestyle{empty}
\raggedbottom

\begin{abstract}
Exploiting complementary optical and acoustic cues from RGB cameras and forward-looking sonar is important for underwater object detection in complex marine environments. However, their distinct perspective and polar imaging geometries make cross-view fusion difficult. Existing detectors fuse pre-rendered Cartesian sonar and RGB images without perspective--polar geometry; under severe single-modality degradation, feature-based fusion loses correspondence and fails to exploit the intact view. Although Cartesian sonar images preserve uniform object scales, converting a polar sector into a rectangle introduces empty exterior regions and pre-encoding Cartesian resampling, reducing detection efficiency. We propose the Polar-Domain Geometric Fusion Detector (\method), which extracts multiscale features directly from RGB images and raw polar sonar arrays for dual-view detection. Its bidirectional Geometry-Guided Cross-View Fusion (GCF) module aligns both views using nominal extrinsics and acquisition metadata, with deformable offsets addressing projection ambiguity and extrinsic drift. GCF also applies discrepancy-aware channel--spatial gating to selectively transfer complementary cues while suppressing interference from a degraded modality. After fusion, Sonar Grid Rectification resamples the fused polar features onto a uniform Cartesian grid, restoring consistent scales for multiscale aggregation and box decoding. We further establish the Challenging RGB--Sonar (C-RGBS) benchmark from synchronized unexploded ordnance recordings with 3D-consistent dual-view annotations and simulated degradations across three RGB and two sonar levels, including unseen near-zero visibility. Comparisons against eleven baselines on C-RGBS show that \method\ improves dual-view detection across different detector architectures under degraded conditions, with pronounced RGB gains under unseen near-zero visibility. The code and dataset are available at \url{https://github.com/yxu9910/PGFDet}.
\end{abstract}


\section{Introduction}
\IEEEPARstart{U}{nderwater} object detection supports marine inspection, benthic mapping, and unexploded ordnance (UXO) clearance~\cite{Dahn2024UXODataset}. Underwater vehicles rely on RGB cameras~\cite{Zhou2024AMSP,Guo2026MFPD} or forward-looking imaging sonar (FLS)~\cite{Li2022TransYOLO,Wang2022MLFFNet} for object detection. RGB cameras capture rich color and texture in clear water, but optical visibility degrades under light attenuation, scattering, and turbidity~\cite{Anwar2018UWCNN}. FLS penetrates turbid water, but suffers from coarse angular resolution, speckle noise, reverberation, acoustic shadows, and elevation ambiguity~\cite{Li2022TransYOLO,Cao2025OAStereo}. Combining synchronized RGB cameras and FLS therefore enables complementary detection under asymmetric degradation, where one view deteriorates while the other remains informative.

\begin{figure}[t]
\centering
\includegraphics[width=\columnwidth]{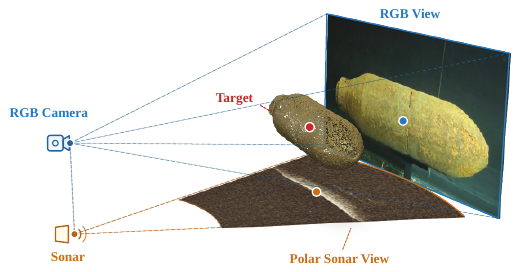}
\caption{Heterogeneous perspective--polar imaging geometry between synchronized RGB and polar sonar views of the same underwater target.}
\label{fig:motivation}
\end{figure}

\begin{figure}[t]
\centering
\includegraphics[width=\columnwidth]{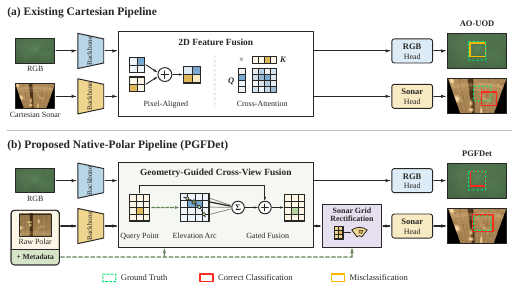}
\caption{Pipeline comparison between existing Cartesian RGB--sonar detectors and \method.}
\label{fig:paradigm}
\end{figure}

Conventional multimodal fusion methods use feature sharing, cross-attention~\cite{An2022ECISNet,Zhang2023CMX,Shen2024ICAFusion}, shift calibration, or dynamic queries~\cite{Zhang2022ARCNN,Yuan2024C2Former,Xie2026MDFDet}, typically assuming comparable perspective viewpoints with modest local offsets. Underwater RGB--sonar detectors apply offline planar registration~\cite{Yu2025AOUOD} or feature-based alignment, attention, and query interaction over pre-rendered Cartesian sonar images~\cite{Chen2025UAMFDet,He2026SCFusion,Chen2026HFA,Zhang2026ChrsNet,Lu2026AOPQNet}. While these methods improve multimodal detection, cross-view matching based on image features becomes unreliable under severe degradation.

As illustrated in Fig.~\ref{fig:motivation}, a perspective camera projects a target onto a 2D image plane without depth, whereas FLS collapses acoustic returns across elevation onto a slant-range and bearing plane. Consequently, the same target differs in appearance and 2D position between views, with one-to-many correspondence in both directions. Direct pixel-wise fusion therefore mixes features from unrelated regions across the mismatched views. Moreover, existing Cartesian-domain pipelines rarely retain sonar acquisition metadata such as the active range window, beam geometry, and sonar roll, leaving fusion reliant on image features alone. Under severe reverberation or near-zero optical visibility, corrupted image features weaken cross-view matching. This leads to missed or drifted detections, single-modality dominance, or cross-modal noise propagation~\cite{Peng2022OGM,Wu2022Greedy,Zhao2025M2DLIF,Park2025MoME}, as illustrated by the AO-UOD example in Fig.~\ref{fig:paradigm}(a).

Beyond cross-view geometric mismatch, pre-rendering Cartesian sonar images also limits representation efficiency. After beamforming, FLS records raw polar sonar arrays in range--beam coordinates, which existing RGB--sonar detectors convert into Cartesian images before feature extraction. Although this conversion provides uniform geometry with consistent physical object scales for multiscale detection, converting a polar sector into a rectangular input introduces large empty exterior regions and range-dependent spatial resampling, reducing detection efficiency.

To address these issues, we propose the Polar-Domain Geometric Fusion Detector (\method) for dual-view RGB--sonar detection, as shown in Fig.~\ref{fig:paradigm}(b). It extracts multiscale features directly from RGB images and raw polar sonar arrays. Bidirectional Geometry-Guided Cross-View Fusion (GCF) then projects cross-view reference points from sonar elevation arcs and camera rays using nominal camera--sonar extrinsics and acquisition metadata, refines them with deformable offsets, and applies discrepancy-aware channel--spatial gating to transfer complementary cues while suppressing degraded-modality interference. After fusion, the fused RGB features proceed to the RGB detection branch, whereas Sonar Grid Rectification (SGR) resamples the fused polar sonar features onto a uniform Cartesian grid, restoring consistent physical object scales for multiscale detection.

Existing public underwater RGB--sonar benchmarks do not jointly provide raw polar sonar arrays, acquisition metadata, calibrated extrinsics, and 3D-consistent dual-view annotations for geometry-guided fusion. They also lack controlled multi-level optical and acoustic degradations under shared ground truth for robustness evaluation, including unseen near-zero optical visibility. The main contributions of this work are summarized as follows:
\begin{itemize}\setlength{\itemsep}{1pt}
\item We propose \method, the first underwater RGB--sonar detector built on raw polar sonar arrays and geometry-guided cross-view fusion. Applying SGR after fusion, it provides uniform Cartesian geometry with consistent physical object scales for multiscale detection while preserving native polar features for cross-view fusion.
\item We design bidirectional GCF, a geometry-guided deformable fusion module for underwater RGB--sonar detection. Roll-conditioned deformable offsets refine the sampling locations obtained by nominal perspective--polar projection, and discrepancy-aware channel--spatial gating suppresses degraded-modality interference.
\item Building upon UXO~\cite{Dahn2024UXODataset}, we establish the Challenging RGB--Sonar (C-RGBS) benchmark with refined RGB boxes, 3D-projected full-body sonar boxes, native polar masks, and recording-disjoint splits. Pairing original frames with simulated degradations across three RGB and two sonar levels, including unseen near-zero optical visibility, under identical ground truth, C-RGBS supports multimodal robustness evaluation.
\end{itemize}

\begin{table*}[!t]
\centering
\caption{Comparison of representative underwater perception datasets. Size reports images for single-modality datasets and synchronized frame pairs for RGB+FLS datasets. C-RGBS is constructed from UXO.}
\label{tab:dataset}
\scriptsize
\setlength{\tabcolsep}{1.8pt}
\renewcommand{\arraystretch}{1.15}
\begin{tabular*}{\textwidth}{@{\extracolsep{\fill}}llclrlcll@{}}
\toprule
Dataset & Venue & Modality & Task & Size & Sonar Format & Extrinsics & Annotations & Degradation \\
\midrule
UATD~\cite{Xie2022UATD} & 2022, Sci. Data & FLS & Detection & 9,200 & Raw polar, Cartesian & -- & Sonar boxes & -- \\
RUOD~\cite{Fu2023RUOD} & 2023, Neurocomputing & RGB & Detection & 14,000 & -- & -- & RGB boxes & RGB \\
\midrule
UXO~\cite{Dahn2024UXODataset} & 2024, OCEANS & RGB+FLS & Detection, pose & 48,462 & Raw polar, Cartesian & Yes & RGB boxes$^*$ & -- \\
RGBS50~\cite{Li2025SCANet} & 2025, TCSVT & RGB+FLS & Tracking & 43,702 & Cartesian & No & Dual-view boxes & Dual-view \\
R-S9~\cite{Zhang2026SVFNet} & 2026, Ocean Eng. & RGB+FLS & Classification & 3,732 & Cartesian & No & Class labels & RGB \\
RGBS2K~\cite{Zhu2026RGBS2K} & 2026, Sci. Data & RGB+FLS & Segmentation & 1,971 & Cartesian & No & Dual-view masks & -- \\
AOMU~\cite{Chen2026HFA} & 2026, JSTARS & RGB+FLS & Detection & 4,000 & Cartesian & Yes & Dual-view boxes & -- \\
SOVIS~\cite{Chen2026SOVIS} & 2026, ICRA-W & RGB+FLS & Detection & 69,481 & Raw polar & No & Dual-view boxes$^*$ & -- \\
\midrule
\textbf{C-RGBS} & Ours & RGB+FLS & Detection & 3,000 & Raw polar, Cartesian & Yes & Dual-view boxes, polar masks & Multi-level dual-view \\
\bottomrule
\multicolumn{9}{@{}l}{\rule{0pt}{9pt}$^*$\,Annotations are provided only on a subset of frames.}
\end{tabular*}
\end{table*}

\section{Related Work}
\label{sec:related}

\subsection{Underwater Object Detection}
Underwater optical object detection focuses on mitigating blur, color distortion, and low contrast. To handle blurry small targets and noisy samples, SWIPENet~\cite{Chen2022SWIPENet} pairs hyper feature pyramids with a sample-weighted loss, while Boosting R-CNN~\cite{Song2023BoostingRCNN} further addresses proposal uncertainty by reweighting hard candidates using region-proposal errors. Because sample reweighting alone does not mitigate feature degradation, AMSP-UOD~\cite{Zhou2024AMSP} disrupts underwater noise via vortex convolution with stochastic perturbation, and MFPD~\cite{Guo2026MFPD} adopts Mamba-based pyramid decoding to capture long-range context against background clutter. Despite these training and architectural advances, optical object detectors depend only on visible contrast and still degrade sharply under strong scattering and turbidity~\cite{Anwar2018UWCNN}.

Sonar object detection operates independently of optical visibility, with CNN-based proposal scoring~\cite{Valdenegro2017Objectness} establishing learned target localization on FLS imagery. To address weak multiscale echoes, irregular target shapes, and background clutter beyond basic CNN features, MLFFNet~\cite{Wang2022MLFFNet} aggregates multilevel features, TransYOLO~\cite{Li2022TransYOLO} combines Transformer context with ellipse localization quality estimation, and Long \textit{et al.}~\cite{Long2023SpecklePrior} incorporate speckle reduction and scene priors. Because sonar-only features still lack visual semantics and face onboard compute limits, KD-YOLOX-ViT~\cite{Aubard2024KDYoloX}, object-level cross-modality distillation~\cite{Aydogmus2026ObjectKD}, and CMHD~\cite{Qiao2026CMHD} transfer teacher or RGB cues into compact sonar detectors during training. However, retaining only the sonar branch at inference leaves these detectors without optical cues when heavy reverberation or acoustic shadows obscure targets.

Multimodal object detection combines complementary sensors at inference. In conventional multimodal fusion, ECISNet~\cite{An2022ECISNet}, CMX~\cite{Zhang2023CMX}, and ICAFusion~\cite{Shen2024ICAFusion} improve cross-modal feature sharing and attention under spatially aligned views. Because real sensor pairs often exhibit positional shifts, AR-CNN~\cite{Zhang2022ARCNN}, C2Former~\cite{Yuan2024C2Former}, and MDFDet~\cite{Xie2026MDFDet} add shift calibration and dynamic fusion for weakly aligned modalities, yet still assume shared perspective image planes. In underwater RGB--sonar detection, where optical cameras and FLS differ in viewing geometry, Cai \textit{et al.}~\cite{Cai2025ShadowSaliency} couple object shadows with camera saliency, while AO-UOD~\cite{Yu2025AOUOD} relies on offline planar coarse registration with twin-branch attention. To remove explicit planar registration, UAMFDet~\cite{Chen2025UAMFDet} introduces deformable alignment with instance-level cross-attention, whereas HFA~\cite{Chen2026HFA}, SCFusion~\cite{He2026SCFusion}, and Chrs-Net~\cite{Zhang2026ChrsNet} expand cross-modal interaction via hierarchical alignment, vision-guided fusion, and Transformer communication. AOPQ-Net~\cite{Lu2026AOPQNet} further incorporates range--azimuth positional encoding on Cartesian sonar inputs with bidirectional discrepancy-based gating and proposal-query modeling.

Although these RGB--sonar detectors perform well when targets remain recognizable in both views, they operate on pre-rendered Cartesian sonar images without camera--sonar extrinsic projection. Once severe acoustic clutter or near-zero optical visibility degrades image features, feature-based matching becomes unreliable and can trigger single-modality dominance~\cite{Peng2022OGM,Wu2022Greedy,Zhao2025M2DLIF} or cross-modal noise propagation~\cite{Park2025MoME}. In contrast, \method\ encodes raw polar sonar arrays directly, guides cross-view alignment with nominal perspective--polar projection using camera--sonar extrinsics and acquisition metadata and learned offsets, and regulates cross-modal transfer through discrepancy-aware gating.

\begin{figure*}[!t]
\centering
\includegraphics[width=\textwidth]{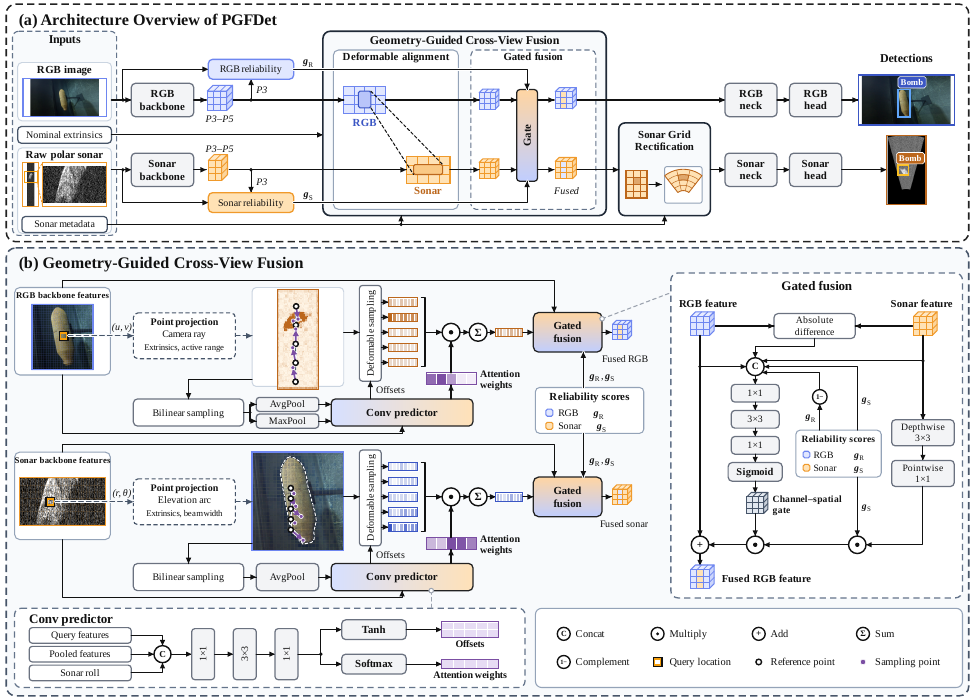}
\caption{Architecture of \method. (a) Overview of \method\ with RGB and polar sonar backbones, modality reliability estimation, Geometry-Guided Cross-View Fusion, and Sonar Grid Rectification. (b) Geometry-Guided Cross-View Fusion, with the Conv predictor expanded at bottom left and Gated fusion for the sonar-to-RGB branch at right.}
\label{fig:architecture}
\end{figure*}

\subsection{Underwater Perception Datasets}
Single-modality benchmarks have driven underwater perception in optical tasks, including RUOD~\cite{Fu2023RUOD} for object detection, UIEB~\cite{Li2020UIEB} for image enhancement, and SUIM~\cite{Islam2020SUIM} for semantic segmentation, alongside FLS benchmarks such as MDFLS~\cite{Singh2021MDFLS} and UATD~\cite{Xie2022UATD}. Because single-modality datasets cannot support training or evaluating synchronized optical--acoustic fusion, paired RGB--sonar benchmarks were constructed for tracking in RGBS50~\cite{Li2025SCANet}, classification in R-S9~\cite{Zhang2026SVFNet}, segmentation in RGBS2K~\cite{Zhu2026RGBS2K}, and object detection in AOMU~\cite{Chen2026HFA}.

However, these paired benchmarks provide Cartesian sonar images and manual 2D annotations, and do not jointly provide the raw polar arrays, acquisition metadata, and released camera--sonar extrinsics needed for geometry-guided fusion in native polar coordinates. Moreover, although R-S9 and RGBS50 include natural degradations, they target classification and tracking rather than controlled dual-view detection under shared ground truth. Synchronized raw-polar collections partly address the input limitation, but \mbox{SOVIS}~\cite{Chen2026SOVIS} lacks calibrated extrinsics, whereas UXO~\cite{Dahn2024UXODataset} lacks sonar detection labels, recording-disjoint splits, and controlled degradation tiers. Building on UXO~\cite{Dahn2024UXODataset}, C-RGBS adds refined RGB boxes, 3D-projected full-body sonar boxes and polar masks, and recording-disjoint splits for geometry-guided dual-view detection. It further introduces controlled multi-level degradations under shared ground truth to support robustness evaluation across both views, as summarized in Table~\ref{tab:dataset}.

\section{Method}

\subsection{Overview}
As shown in Fig.~\ref{fig:architecture}(a), \method\ takes synchronized RGB images, raw polar sonar arrays, nominal camera--sonar extrinsics, and sonar acquisition metadata as input. The metadata includes the roll angle, active range window, and beam-angle table. Two separate backbones extract native P3--P5 features $\{\mathbf{F}_{\mathrm{R}}^{(l)}\}$ and $\{\mathbf{F}_{\mathrm{S}}^{(l)}\}$, while parallel estimators predict global reliability scores $g_{\mathrm{R}}$ and $g_{\mathrm{S}}$ from P3 features and input statistics. At each scale $l$, GCF performs bidirectional alignment and gated fusion between these native features to produce $\{\widetilde{\mathbf{F}}_{\mathrm{R}}^{(l)}\}$ and $\{\widetilde{\mathbf{F}}_{\mathrm{S}}^{(l)}\}$. The fused RGB features enter the RGB neck and detection head to produce RGB detections. Meanwhile, SGR resamples $\{\widetilde{\mathbf{F}}_{\mathrm{S}}^{(l)}\}$ onto a uniform Cartesian grid $\{\widehat{\mathbf{F}}_{\mathrm{S}}^{(l)}\}$ before the sonar neck and head produce sonar detections. During training, an auxiliary post-fusion polar segmentation head provides additional mask supervision and is removed at inference.

This stage order addresses the geometric trade-off between polar and Cartesian sonar representations by deferring polar-to-Cartesian conversion from the input image to the feature level. Encoding raw polar sonar arrays preserves the native range--beam sampling layout, eliminating pre-encoding polar-to-Cartesian resampling and wasted computation on empty exterior regions. It also keeps physical disturbances aligned with the range--beam axes, allowing GCF to interact purely over valid acoustic cells. Applying SGR then restores uniform Cartesian geometry for multiscale aggregation and box decoding.

\subsection{Geometry-Guided Cross-View Fusion}
\label{sec:gcf}
At each scale $l$, GCF cascades geometry-guided deformable alignment and gated cross-modal fusion with independent parameters for the two directions (Fig.~\ref{fig:architecture}(b)). Deformable alignment addresses perspective--polar projection ambiguity and compensates for extrinsic residuals by sampling features from the corresponding 3D scene region in each stream's native coordinates. Gated fusion then suppresses degraded-modality interference and selectively integrates complementary cues to enhance each modality.

\textbf{Geometry-Guided Deformable Alignment.}
This step maps each location in one view to candidate coordinates in the companion view via nominal projection. In the RGB-to-sonar direction, each polar location $\mathbf{x}=(r,\theta)$ specifies slant range and horizontal bearing while leaving vertical elevation unknown. The corresponding 3D points therefore form an elevation arc rather than a single point. The branch samples $K$ candidate elevation angles $\alpha_k$ across the sonar vertical beamwidth to build 3D hypotheses in sonar coordinates and transforms them into the camera frame using the nominal camera--sonar extrinsics $(\mathbf{R}_{\mathrm{CS}}, \mathbf{t}_{\mathrm{CS}})$ via
\begin{equation}
\begin{aligned}
\mathbf{p}_{\mathrm{S},k} &= r\left[-\sin\theta\cos\alpha_k,\; \sin\alpha_k,\; \cos\theta\cos\alpha_k\right]^\top,\\
\mathbf{p}_{\mathrm{C},k} &= \mathbf{R}_{\mathrm{CS}}\mathbf{p}_{\mathrm{S},k} + \mathbf{t}_{\mathrm{CS}},
\end{aligned}
\label{eq:s2r_proj}
\end{equation}
and projects $\mathbf{p}_{\mathrm{C},k}$ onto the scale-$l$ RGB feature map to obtain $K$ reference points $\{\mathbf{u}_k^{(l)}\}_{k=1}^{K}$.

In practice, platform motion, mounting tolerances, and sonar roll shift rigid projections away from the true RGB target. Moreover, only a subset of elevation hypotheses intersects the object surface rather than background water. Conditioned on the polar sonar feature $\mathbf{F}_{\mathrm{S}}^{(l)}$, masked average-pooled RGB features sampled at $\{\mathbf{u}_k^{(l)}\}$, and the periodic sonar roll encoding $(\sin\phi, \cos\phi)$, a $1\times 1$--$3\times 3$--$1\times 1$ convolutional predictor estimates bounded offsets $\Delta\mathbf{u}_k^{(l)}$ via $\tanh$ and normalized attention weights $w_k^{(l)}$ via softmax over valid in-view reference points. The RGB feature aligned to polar location $\mathbf{x}$ is then aggregated as
\begin{equation}
\overline{\mathbf{F}}_{\mathrm{R}\to\mathrm{S}}^{(l)}(\mathbf{x}) = \sum_{k=1}^{K} w_k^{(l)}\,\mathcal{S}\!\left(\mathbf{V}_{\mathrm{R}}^{(l)},\,\mathbf{u}_k^{(l)} + \Delta\mathbf{u}_k^{(l)}\right),
\label{eq:gcf}
\end{equation}
where $\mathcal{S}(\cdot,\cdot)$ denotes bilinear sampling and $\mathbf{V}_{\mathrm{R}}^{(l)}$ is the projected RGB value feature.

Symmetrically, in the sonar-to-RGB direction, each RGB query pixel $(u,v)$ defines a normalized 3D camera ray $\mathbf{d}_{\mathrm{C}}$ with unknown depth. The reverse branch samples $K$ camera-axis depths $z_k$ within bounds derived from the active sonar range window, transforms them into sonar coordinates via
\begin{equation}
\mathbf{p}_{\mathrm{S},k}' = \mathbf{R}_{\mathrm{CS}}^\top\!\left(z_k\mathbf{d}_{\mathrm{C}} - \mathbf{t}_{\mathrm{CS}}\right),
\label{eq:r2s_proj}
\end{equation}
and projects $\mathbf{p}_{\mathrm{S},k}'$ onto the polar sonar feature map via its slant range and bearing. Because compact target echoes occupy only a small segment of each ray amid broad water-column and seabed returns, simple averaging can dilute salient acoustic cues. The reverse branch therefore combines masked average pooling and max pooling over these depth candidates when predicting offsets and weights, preserving strong echoes under optical degradation. Both branches thus provide each stream with a spatially aligned companion feature map in its native coordinates.

\textbf{Gated Cross-Modal Fusion.}
Directly adding aligned features under asymmetric degradation would propagate optical turbidity or acoustic clutter into an intact stream. To selectively transfer complementary cues while suppressing degraded-modality interference, GCF applies a dual-level gated residual update. Specifically, the polar sonar feature map is updated as
\begin{equation}
\widetilde{\mathbf{F}}_{\mathrm{S}}^{(l)} = \mathbf{F}_{\mathrm{S}}^{(l)} + g_{\mathrm{R}}\,\mathbf{G}_{\mathrm{R}\to\mathrm{S}}^{(l)} \odot \Phi_{\mathrm{S}}^{(l)}\!\left(\overline{\mathbf{F}}_{\mathrm{R}\to\mathrm{S}}^{(l)}\right),
\label{eq:gate}
\end{equation}
where $\odot$ denotes elementwise multiplication and $\Phi_{\mathrm{S}}^{(l)}$ is a depthwise separable convolutional layer.

The global reliability score $g_{\mathrm{R}} \in (0,1)$ is estimated from the pooled P3 RGB feature and input intensity--gradient statistics, acting as an image-level validity prior against corrupted inputs. For fine-grained modulation under optical turbidity and acoustic clutter, the channel--spatial gate $\mathbf{G}_{\mathrm{R}\to\mathrm{S}}^{(l)}$ has the same shape as $\mathbf{F}_{\mathrm{S}}^{(l)}$ and is generated by a $1\times 1$--$3\times 3$--$1\times 1$ convolutional block with sigmoid activation. It takes the paired features, their absolute difference, and the reliability priors $g_{\mathrm{R}}$ and $1 - g_{\mathrm{S}}$ as input. This gate selectively transfers complementary cues on target regions, such as optical boundaries across acoustic shadows or sonar echoes under turbidity, while suppressing localized clutter mismatches. The RGB feature map is updated symmetrically via the sonar-to-RGB branch. The fused RGB features then enter the RGB neck directly, whereas the fused polar sonar features are passed to SGR.

\begin{figure*}[!t]
\centering
\includegraphics[width=0.94\textwidth]{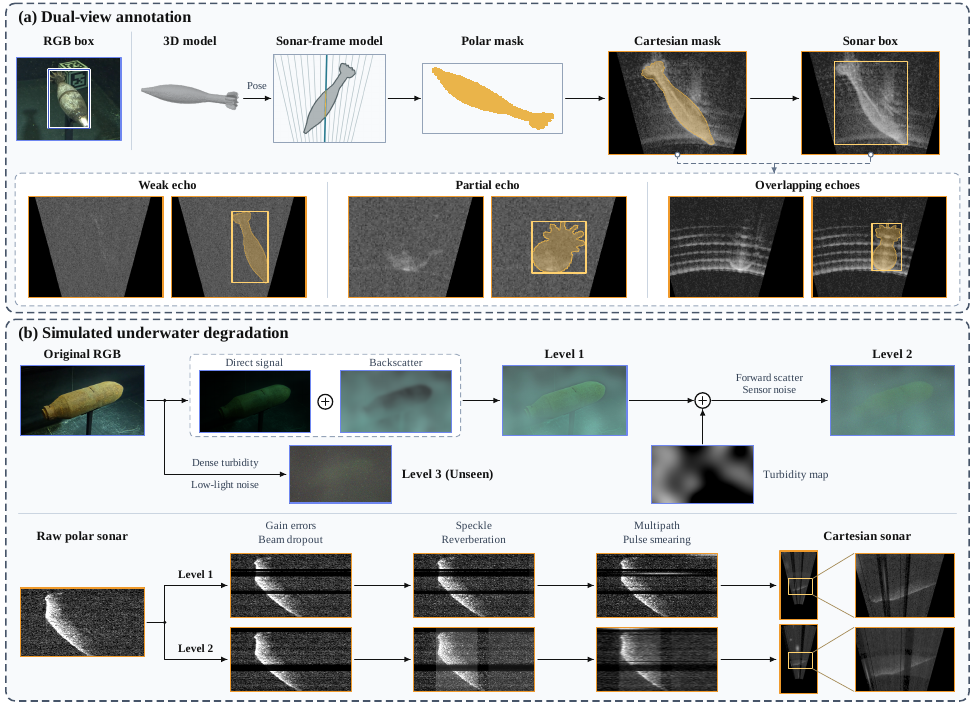}
\caption{Construction of the Challenging RGB--Sonar (C-RGBS) benchmark. (a) Dual-view annotation. Gold marks the projected full target body on the native range--beam grid and in the Cartesian sonar image, where its extent defines the sonar bounding box. Each sonar example pairs the measured image with the projected full-body mask and sonar bounding box. (b) Simulated underwater degradation. RGB frames are degraded in image space, whereas raw polar sonar arrays are degraded on the native range--beam grid before polar-to-Cartesian conversion.}
\label{fig:benchmark}
\end{figure*}

\subsection{Sonar Grid Rectification}
\label{sec:sgr}
In polar space, radial beam spreading causes fixed-width acoustic targets to shrink angularly with slant range, disrupting the spatially uniform object scales assumed by multiscale feature aggregation and Cartesian box decoding. To restore Cartesian scale consistency after polar-domain fusion, SGR deterministically resamples the fused polar sonar features from GCF onto a uniform Cartesian grid matching the spatial dimensions of each Cartesian scale (Fig.~\ref{fig:architecture}(a)). Using the active range window and beam-angle table, each Cartesian grid location $\mathbf{p}$ maps to its polar coordinate via the inverse transformation $\Pi_{\mathrm{cart}}^{-1}(\mathbf{p})$. The rectified feature at scale $l$ is computed as
\begin{equation}
\widehat{\mathbf{F}}_{\mathrm{S}}^{(l)}(\mathbf{p}) = m_{\mathrm{cart}}^{(l)}(\mathbf{p})\,\mathcal{S}\!\left(\widetilde{\mathbf{F}}_{\mathrm{S}}^{(l)},\,\Pi_{\mathrm{cart}}^{-1}(\mathbf{p})\right),
\label{eq:sgr}
\end{equation}
where $m_{\mathrm{cart}}^{(l)}(\mathbf{p}) \in \{0,1\}$ is a binary valid-sector mask that suppresses exterior locations outside the acoustic swath. SGR provides uniform Cartesian geometry for multiscale aggregation, feature refinement, and box decoding, while preserving the benefits of polar-domain encoding and fusion.

\subsection{Loss Function}
\label{sec:aux}
The overall training objective combines per-modality detection losses with three auxiliary terms:
\begin{equation}
\mathcal{L} = \mathcal{L}_{\mathrm{det}} + \lambda_{\mathrm{c}}\mathcal{L}_{\mathrm{corr}} + \lambda_{\mathrm{m}}\mathcal{L}_{\mathrm{mask}} + \lambda_{\mathrm{r}}\mathcal{L}_{\mathrm{rel}},
\label{eq:loss}
\end{equation}
where $\mathcal{L}_{\mathrm{det}}$ sums the RGB and sonar detection losses, and $\lambda_{\mathrm{c}}, \lambda_{\mathrm{m}}, \lambda_{\mathrm{r}}$ weight the cross-view correspondence loss $\mathcal{L}_{\mathrm{corr}}$, the acoustic mask loss $\mathcal{L}_{\mathrm{mask}}$, and the reliability loss $\mathcal{L}_{\mathrm{rel}}$, respectively.

The correspondence loss $\mathcal{L}_{\mathrm{corr}}$ aligns bidirectional deformed sampling across P3--P5 with valid normalized cross-view target correspondences, averaging the Smooth-L1 errors of the attention-weighted location and the closest deformed candidate to accommodate multi-surface intersections on elongated targets. The acoustic mask loss $\mathcal{L}_{\mathrm{mask}}$ supervises a training-only two-channel post-fusion polar P3 segmentation head with full-body and visible-echo masks to mitigate single-modality dominance and encourage RGB-to-sonar completion under acoustic shadowing. The reliability loss $\mathcal{L}_{\mathrm{rel}}$ averages binary cross-entropy over $g_{\mathrm{R}}$ and $g_{\mathrm{S}}$ using soft targets derived from training-time random modality dropout.

\section{Experiments}

\subsection{Challenging RGB--Sonar Benchmark}
\textbf{Dataset construction.}
C-RGBS contains 30 synchronized recordings from UXO~\cite{Dahn2024UXODataset}, with 100 RGB--sonar frame pairs uniformly sampled from each recording. The resulting 3,000 pairs cover 100-lb bombs, 120-mm mortar rounds, and 30-lb incendiary devices. The 30 recordings are partitioned into recording-disjoint splits of 15 training, 6 validation, and 9 test recordings, balanced equally across the three classes to provide 1,500 training, 600 validation, and 900 test pairs. Each frame pair includes a $1920\times 1080$ RGB image and a raw polar sonar array with $R$ range bins and 128 beams. Of the 3,000 selected frames, 2,000 have $R = 441$ and 1,000 have $R = 780$. C-RGBS also retains Cartesian sonar images, nominal camera--sonar extrinsics, and sonar acquisition metadata. The selected recordings further cover challenging acquisition geometries and acoustic conditions, including sensor tilt angles from $-22^\circ$ to $-42^\circ$, $90^\circ$ sonar roll, partial acoustic shadowing, and seabed reverberation.

\textbf{Dual-view annotation.}
Fig.~\ref{fig:benchmark}(a) illustrates the dual-view annotation pipeline of C-RGBS. On the RGB stream, C-RGBS refines the coarse UXO boxes into tight target bounding boxes for all 3,000 frames. In FLS images, weak or partial echoes, acoustic shadows, and overlapping echoes and reverberation can make it difficult to delineate the full target extent manually. The sonar pipeline transforms the UXO 3D target models into the sonar frame using the recorded sensor poses and projects them onto the native range--beam grid to form full-body polar masks, which are mapped onto the Cartesian sonar image to derive sonar bounding boxes covering the projected target extent within the active swath, including acoustically shadowed portions. In addition to these full-body masks, \mbox{C-RGBS} provides visible-echo masks extracted from sonar intensity for all 3,000 frames and 3D-projected cross-view target correspondences on 1,200 training frames with verified model-to-RGB alignment.

\textbf{Simulated underwater degradation.}
As shown in Fig.~\ref{fig:benchmark}(b), C-RGBS applies physical degradation models to the original UXO recordings without using target annotations. All variants share the same ground truth. RGB degradation is divided into three levels. Level-1 (Lv.1) RGB models moderate turbidity using the Beer--Lambert law and Jaffe--McGlamery model~\cite{Anwar2018UWCNN}, combining a wavelength-attenuated direct signal and backscatter over a pseudo-depth field. Level-2 (Lv.2) RGB adds non-uniform turbidity, forward-scattering blur, particle backscatter, and sensor noise. Level-3 (Lv.3) RGB simulates near-zero visibility from dense turbidity with low-light sensor noise and is held out from training and model selection.

Level-1 and Level-2 sonar simulate moderate and severe acoustic disturbances directly on the raw range--beam arrays, including gain errors along the range and beam axes, beam dropout, speckle, reverberation, multipath ghosts, and pulse smearing. The same polar-to-Cartesian conversion is used for the original and degraded arrays.

\begin{table*}[!t]
\centering
\caption{Quantitative comparison on C-RGBS. Best, second-, and third-best results are in \textcolor{rankred}{red}, \textcolor{rankgreen}{green}, and \textcolor{rankblue}{blue}.}
\label{tab:comparison}
\scriptsize
\setlength{\tabcolsep}{1.8pt}
\renewcommand{\arraystretch}{1.12}
\begin{tabular*}{\textwidth}{@{\extracolsep{\fill}}lllrrrrrrrrrrr@{}}
\toprule
& & & \multicolumn{2}{c}{Clean AP (\%)} & \multicolumn{5}{c}{Degraded RGB (\%)} & \multicolumn{4}{c}{Degraded Sonar (\%)} \\
\cmidrule(lr){4-5}\cmidrule(lr){6-10}\cmidrule(l){11-14}
& & & & & \multicolumn{3}{c}{Mean} & \multicolumn{2}{c}{Lv.3} & \multicolumn{3}{c}{Mean} & \multicolumn{1}{c}{Lv.2} \\
\cmidrule(lr){6-8}\cmidrule(lr){9-10}\cmidrule(lr){11-13}\cmidrule(l){14-14}
Method & Venue & Modality & RGB$\uparrow$ & Sonar$\uparrow$ & AP$\uparrow$ & AP50$\uparrow$ & AP75$\uparrow$ & AP$\uparrow$ & AP75$\uparrow$ & AP$\uparrow$ & AP50$\uparrow$ & AP75$\uparrow$ & AP$\uparrow$ \\
\midrule
\multicolumn{14}{l}{\textit{Generic Single-Modality Detectors}} \\
YOLO26-s~\cite{Jocher2026YOLO26} & 2026 & RGB / Sonar & 97.32 & 72.84 & 70.22 & 75.82 & 73.63 & 1.66 & 2.02 & 68.70 & 91.59 & 77.35 & 63.09 \\
RT-DETR-l~\cite{Zhao2024RTDETR} & 2024, CVPR & RGB / Sonar & \rankone{97.96} & 72.82 & 70.95 & 75.11 & 74.01 & 0.23 & 0.10 & 67.41 & 93.45 & 75.75 & 61.01 \\
\midrule
\multicolumn{14}{l}{\textit{Underwater Single-Modality Detectors}} \\
AMSP-UOD~\cite{Zhou2024AMSP} & 2024, AAAI & RGB & 93.92 & -- & 68.09 & 75.34 & 72.86 & 1.19 & 1.63 & -- & -- & -- & -- \\
KD-YOLOX-ViT~\cite{Aubard2024KDYoloX} & 2024 & Sonar & -- & 61.62 & -- & -- & -- & -- & -- & 57.32 & 86.74 & 61.18 & 52.06 \\
CMHD~\cite{Qiao2026CMHD} & 2026, Sensors & RGB$\rightarrow$Sonar & -- & 58.60 & -- & -- & -- & -- & -- & 54.63 & 77.14 & 61.92 & 47.90 \\
\midrule
\multicolumn{14}{l}{\textit{Multimodal Fusion Detectors}} \\
ECISNet~\cite{An2022ECISNet} & 2022, SPL & RGB+Sonar & \rankthree{97.33} & 74.75 & \rankthree{74.93} & 88.10 & 77.63 & 21.91 & 15.47 & 70.89 & 92.61 & 79.78 & 65.70 \\
CMX~\cite{Zhang2023CMX} & 2023, TITS & RGB+Sonar & 96.62 & \rankthree{74.84} & 73.68 & 88.83 & 75.04 & 19.29 & 9.51 & \rankthree{71.19} & 93.57 & 78.66 & 66.15 \\
C2Former~\cite{Yuan2024C2Former} & 2024, TGRS & RGB+Sonar & 96.38 & 73.37 & 74.65 & \rankthree{89.60} & \rankthree{78.15} & \rankthree{27.29} & \rankthree{22.91} & 70.05 & \rankthree{94.24} & 79.21 & 65.01 \\
ICAFusion~\cite{Shen2024ICAFusion} & 2024, PR & RGB+Sonar & 96.66 & 74.67 & 74.73 & 89.06 & 77.08 & 22.55 & 14.79 & 71.18 & 93.52 & \ranktwo{80.77} & \rankthree{66.62} \\
AO-UOD~\cite{Yu2025AOUOD} & 2025, JOE & RGB+Sonar & 96.88 & 74.74 & 73.82 & 86.14 & 77.02 & 19.76 & 15.56 & 70.90 & 93.66 & 79.16 & 65.61 \\
Chrs-Net~\cite{Zhang2026ChrsNet} & 2026, JMSE & RGB+Sonar & 95.92 & 72.39 & 74.26 & 86.63 & 76.81 & 22.75 & 17.71 & 67.96 & 93.98 & 76.10 & 63.09 \\
\midrule
\multicolumn{14}{l}{\textit{Proposed Method}} \\
\textbf{Ours-Y} (YOLO26-s) & -- & RGB+Sonar & 96.28 & \ranktwo{76.70} & \ranktwo{78.13} & \rankone{91.87} & \ranktwo{81.76} & \ranktwo{34.80} & \ranktwo{33.25} & \ranktwo{73.79} & \ranktwo{96.42} & \rankthree{79.88} & \ranktwo{70.32} \\
\textbf{Ours-R} (RT-DETR-l) & -- & RGB+Sonar & \ranktwo{97.92} & \rankone{79.35} & \rankone{79.18} & \ranktwo{91.51} & \rankone{82.81} & \rankone{36.28} & \rankone{36.60} & \rankone{75.56} & \rankone{97.15} & \rankone{82.50} & \rankone{70.52} \\
\bottomrule
\end{tabular*}
\end{table*}

\begin{figure*}[!t]
\centering
\includegraphics[width=0.90\textwidth]{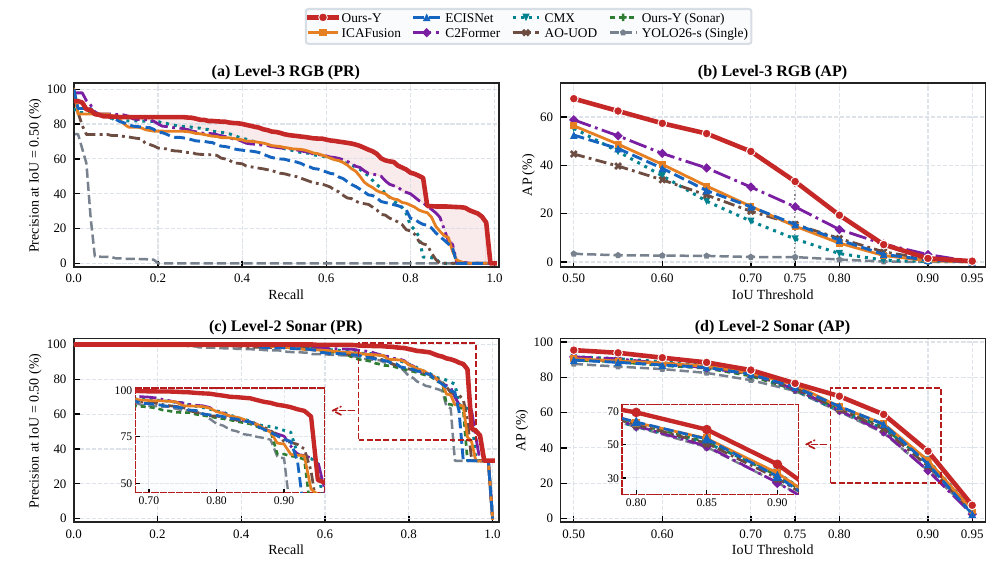}
\caption{PR curves and AP at different IoU thresholds for Ours-Y and same-backbone \mbox{YOLO26-s} baselines on C-RGBS under (a), (b) Level-3 RGB and (c), (d) Level-2 sonar degradation.}
\label{fig:diagnostics}
\end{figure*}

\subsection{Experimental Setup}
\textbf{Implementation details.}
By default, \method\ uses \mbox{YOLO26-s}~\cite{Jocher2026YOLO26} for both streams. RGB and Cartesian sonar inputs are resized to $640\times 640$, and raw polar sonar arrays are resized to $640\times 256$. GCF uses $K=5$ elevation points over $[-7^\circ, 7^\circ]$ and $K=5$ depth points, with a normalized offset bound of 0.30 in $[-1,1]$ coordinates. Multimodal models are initialized from single-modality checkpoints trained on the original, Level-1, and Level-2 variants. Training uses six pairings on the training split, combining the original pair, three single-view degraded pairs with Level-2 RGB or Level-1 or Level-2 sonar, and two matched dual-degraded pairs at Level 1 and Level 2.

We train \mbox{YOLO26-s} models for 15 epochs in FP16 and \mbox{RT-DETR-l} variants for 12 epochs in BF16 using AdamW with batch size 16, one-epoch warmup, and cosine decay. Base learning rates are $3\times 10^{-4}$ for fusion modules, $1.5\times 10^{-5}$ for backbones, and $7.5\times 10^{-5}$ for necks and heads, with modality dropout probabilities of 0.15 for RGB and 0.05 for sonar applied identically across all multimodal baselines. We use Smooth-L1 with $\beta=0.05$ for $\mathcal{L}_{\mathrm{corr}}$, binary cross-entropy plus Dice for $\mathcal{L}_{\mathrm{mask}}$, and binary cross-entropy for $\mathcal{L}_{\mathrm{rel}}$ using soft dropout targets of 0.95 for retained and 0.05 for dropped modalities. The loss weights are set to $\lambda_{\mathrm{c}}=2.0$, $\lambda_{\mathrm{m}}=0.5$, and $\lambda_{\mathrm{r}}=0.2$.

\textbf{Evaluation protocol and metrics.}
Evaluation covers the six training pairings and three unseen pairings: Lv.2 RGB with Lv.1 sonar, Lv.3 RGB with clean sonar, and Lv.3 RGB with Lv.1 sonar. Each model uses a single checkpoint selected on the original, Level-1, and Level-2 validation tiers across all nine scenarios. We evaluate detection with COCO AP, AP50, and AP75~\cite{Lin2014COCO} in percent per view, reporting clean AP on the original pairs, all three metrics averaged over all eight degraded pairings to measure single-checkpoint robustness across asymmetric and dual degradations, and Lv.3 RGB AP and AP75 together with Lv.2 Sonar AP, averaged over their respective test pairings. Under the same COCO protocol, we also plot Precision--Recall (PR) curves at $\mathrm{IoU}=0.50$, macro-averaged over the three classes across 101 recall thresholds, together with AP over the ten IoU thresholds from 0.50 to 0.95. Latency and FPS are measured on an NVIDIA RTX 4090 GPU at batch size 1, using FP16 by default and BF16 for \mbox{RT-DETR-l}.

\subsection{Quantitative Comparison}

We compare \method\ with eleven external detection baselines, including generic CNN and Transformer detectors~\cite{Jocher2026YOLO26,Zhao2024RTDETR}, an underwater RGB detector~\cite{Zhou2024AMSP}, sonar detection and cross-modal distillation methods~\cite{Aubard2024KDYoloX,Qiao2026CMHD}, and multimodal fusion methods~\cite{Zhang2026ChrsNet,Yu2025AOUOD,An2022ECISNet,Zhang2023CMX,Yuan2024C2Former,Shen2024ICAFusion}. Table~\ref{tab:comparison} reports the results on C-RGBS using the same data splits. The \mbox{YOLO26-s} and \mbox{RT-DETR-l} models of \method\ are denoted as Ours-Y and Ours-R, respectively, and their single-modality native-polar sonar counterparts with SGR as Ours-Y (Sonar) and Ours-R (Sonar). In Table~\ref{tab:comparison}, RGB~/~Sonar denotes separate single-modality models without cross-view fusion, and RGB$\rightarrow$Sonar denotes cross-modal distillation with sonar-only inference. To compare against currently open-source and reproducible cross-modal and underwater fusion methods, we adapt the fusion modules of AO-UOD, ECISNet, CMX, C2Former, and ICAFusion to a dual-stream \mbox{YOLO26-s} detector with separate RGB and sonar heads, while \mbox{Chrs-Net} retains its native dual-stream architecture. All external sonar and multimodal baselines use pre-rendered Cartesian sonar images, whereas \method\ encodes raw polar sonar arrays. Ours-Y and Ours-R achieve the best results on ten of the eleven metrics, including clean Sonar AP and all nine metrics under degraded conditions.

Bidirectional fusion improves detection when either modality degrades. Under degraded RGB, both \method\ models exceed the best RGB-only detector by 7.18--8.23 points in mean degraded RGB AP and outperform all six external multimodal baselines on the reported degraded RGB metrics. Under Level-3 RGB, geometry-guided sonar cues enable Ours-Y and Ours-R to achieve 34.80\% and 36.28\% RGB AP, respectively, while RGB-only detectors reach 0.23\%--1.66\%. On the sonar stream, paired optical cues allow Ours-Y and Ours-R to exceed the best Cartesian sonar-only detector by 3.86--6.51 points on clean sonar and 7.23--7.43 points on Level-2 sonar, while surpassing cross-modal distillation by more than 22 points on Level-2 sonar.

\begin{table}[!htbp]
\centering
\caption{Model complexity and inference speed on C-RGBS measured on a single RTX 4090 GPU.}
\label{tab:complexity}
\scriptsize
\setlength{\tabcolsep}{1.5pt}
\renewcommand{\arraystretch}{1.14}
\begin{tabular*}{\columnwidth}{@{\extracolsep{\fill}}llrrrr@{}}
\toprule
Method & Input & \makecell[r]{Params\\(M)$\downarrow$} & GFLOPs$\downarrow$ & \makecell[r]{Latency\\(ms)$\downarrow$} & FPS$\uparrow$ \\
\midrule
\multicolumn{6}{l}{\textit{Single-Modality (RGB or Sonar)}} \\
YOLO26-s & 640$\times$640 & 9.95 & 22.44 & 4.97 & 201.0 \\
RT-DETR-l & 640$\times$640 & 32.81 & 109.19 & 14.85 & 67.3 \\
AMSP-UOD & 640$\times$640 & 10.36 & 23.48 & 3.54 & 282.1 \\
KD-YOLOX-ViT & 640$\times$640 & 8.94 & 26.68 & 3.16 & 316.6 \\
CMHD & 640$\times$640 & 8.09 & 25.38 & 2.78 & 359.4 \\
\textbf{Ours-Y (Sonar)} & 640$\times$256 & 9.95 & 15.16 & 4.26 & 234.9 \\
\textbf{Ours-R (Sonar)} & 640$\times$256 & 32.81 & 80.71 & 9.75 & 102.5 \\
\midrule
\multicolumn{6}{l}{\textit{Multimodal (RGB+Sonar)}} \\
Chrs-Net & 640$\times$640, 640$\times$640 & 82.92 & 237.41 & 23.32 & 42.9 \\
AO-UOD & 640$\times$640, 640$\times$640 & 22.41 & 54.33 & 9.56 & 104.6 \\
ECISNet & 640$\times$640, 640$\times$640 & 32.64 & 91.34 & 10.13 & 98.7 \\
CMX & 640$\times$640, 640$\times$640 & 23.18 & 55.62 & 13.01 & 76.9 \\
C2Former & 640$\times$640, 640$\times$640 & 24.69 & 62.48 & 12.88 & 77.7 \\
ICAFusion & 640$\times$640, 640$\times$640 & 22.75 & 50.37 & 15.72 & 63.6 \\
\textbf{Ours-Y} & 640$\times$640, 640$\times$256 & 25.15 & 54.92 & 12.34 & 81.0 \\
\textbf{Ours-R} & 640$\times$640, 640$\times$256 & 69.65 & 207.47 & 24.83 & 40.3 \\
\bottomrule
\end{tabular*}
\end{table}

\begin{figure*}[!t]
\centering
\includegraphics[width=0.90\textwidth]{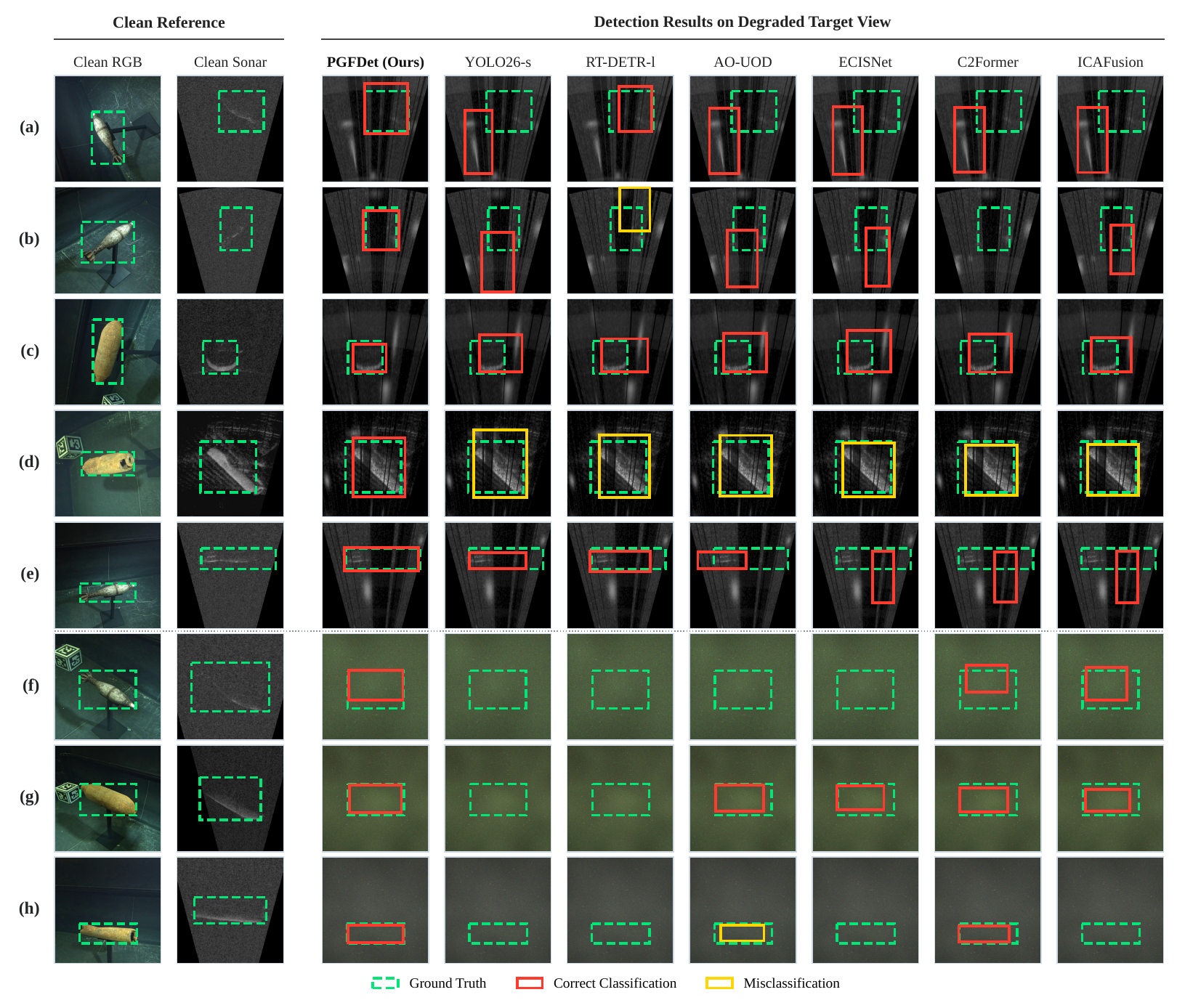}
\caption{Qualitative comparison of \method\ against six baselines on eight C-RGBS scenarios covering Level-2 dual-degraded sonar views in (a)--(e) and Level-3 RGB with Level-1 sonar in (f)--(h). Dashed green, solid red, and solid amber boxes denote ground truth, correct classifications, and misclassifications, respectively. (a) $90^\circ$-roll shadowing on a mortar. (b) Clutter and beam dropout on a mortar. (c) $90^\circ$-roll partial echo on a bomb. (d) $90^\circ$-roll heavy noise on an incendiary. (e) Attenuated mortar echo. (f)--(h) Mortar, bomb, and incendiary targets.}
\label{fig:qualitative}
\end{figure*}

Ours-Y surpasses the best external multimodal baselines by 3.20 points in mean degraded RGB AP and 2.60 points in mean degraded Sonar AP. The advantage is most pronounced under Level-3 RGB, with margins of 7.51 points in AP and 10.34 points in AP75. Ours-R achieves corresponding margins of 8.99 and 13.69 points. These results show the effectiveness of native polar encoding and geometry-guided fusion across both CNN and Transformer detectors, particularly when severe degradation weakens feature-based correspondence.

Fig.~\ref{fig:diagnostics}(a) and (c) show that Ours-Y maintains higher precision across the recall range under Level-3 RGB and sustains high precision even at 0.90 recall under Level-2 sonar degradation, while Ours-Y (Sonar) already outperforms Cartesian \mbox{YOLO26-s} on Level-2 sonar before optical fusion. The wider AP margins at 0.75 IoU for Level-3 RGB and 0.90 IoU for Level-2 sonar in Fig.~\ref{fig:diagnostics}(b) and (d) indicate improved localization under stricter overlap criteria.

Table~\ref{tab:complexity} summarizes model complexity and inference speed, including GCF and SGR for \method. Using compact $640\times256$ polar inputs without empty exterior regions, Ours-Y (Sonar) reduces GFLOPs by 32.4\% and latency by 14.3\% relative to Cartesian sonar-only \mbox{YOLO26-s}, while Ours-R (Sonar) reduces GFLOPs by 26.1\% and latency by 34.3\% relative to Cartesian \mbox{RT-DETR-l}. In the full dual-view detector, these polar-domain savings help offset the overhead of GCF and SGR, allowing Ours-Y to run faster than four of the six multimodal baselines while maintaining real-time throughput for both Ours-Y and Ours-R.

\subsection{Qualitative Comparison}
\begin{figure*}[!t]
\centering
\includegraphics[width=0.94\textwidth]{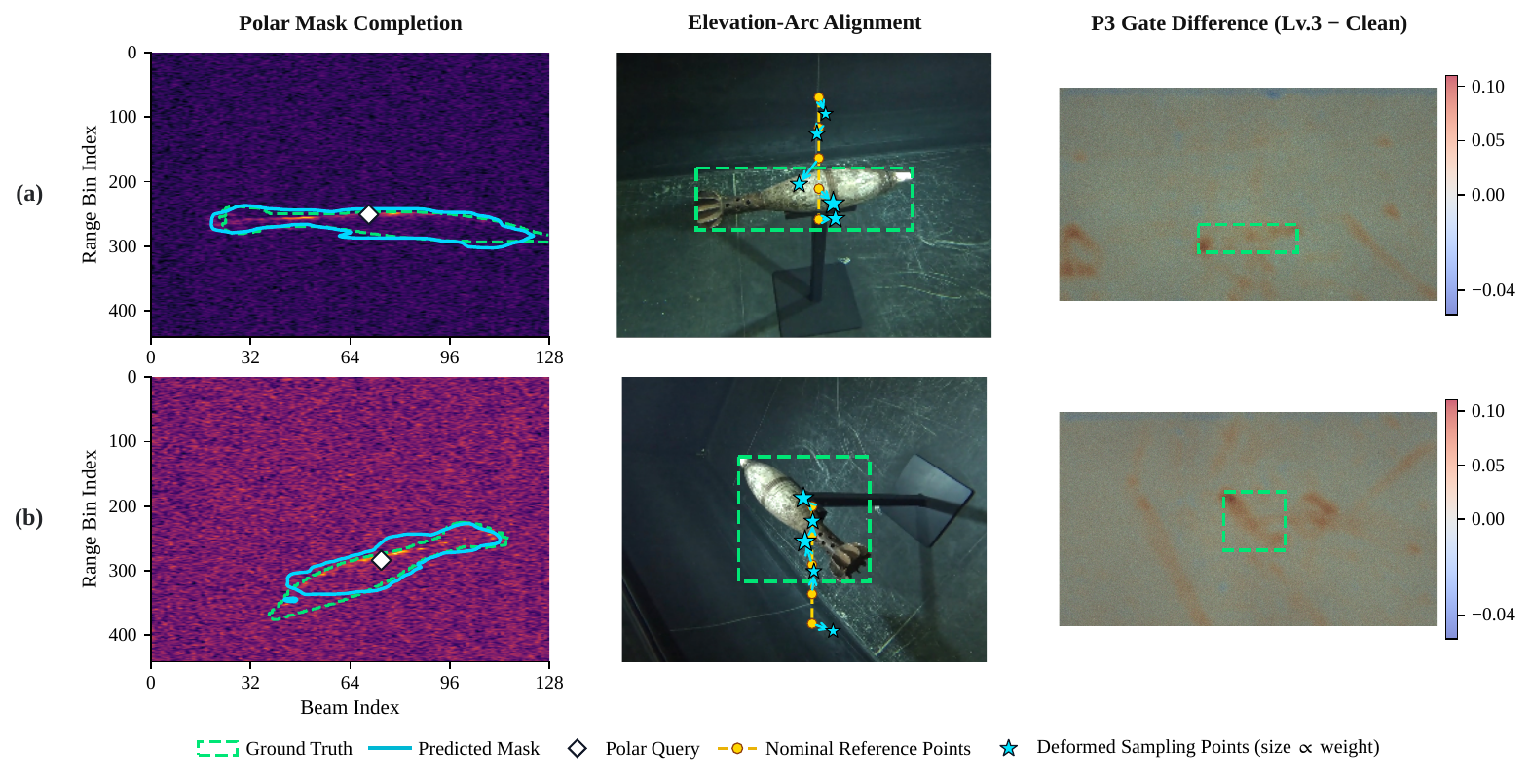}
\caption{Mechanism visualization of \method\ on (a) $0^\circ$-roll and (b) shadowed $90^\circ$-roll 120-mm mortar frames. The three columns show raw polar sonar with the ground-truth contour and predicted mask, nominal and deformed RGB elevation sampling points for the marked polar query, and the P3 Level-3-minus-clean sonar-to-RGB gate difference.}
\label{fig:mechanism}
\end{figure*}

\begin{figure*}[!t]
\centering
\includegraphics[width=\textwidth]{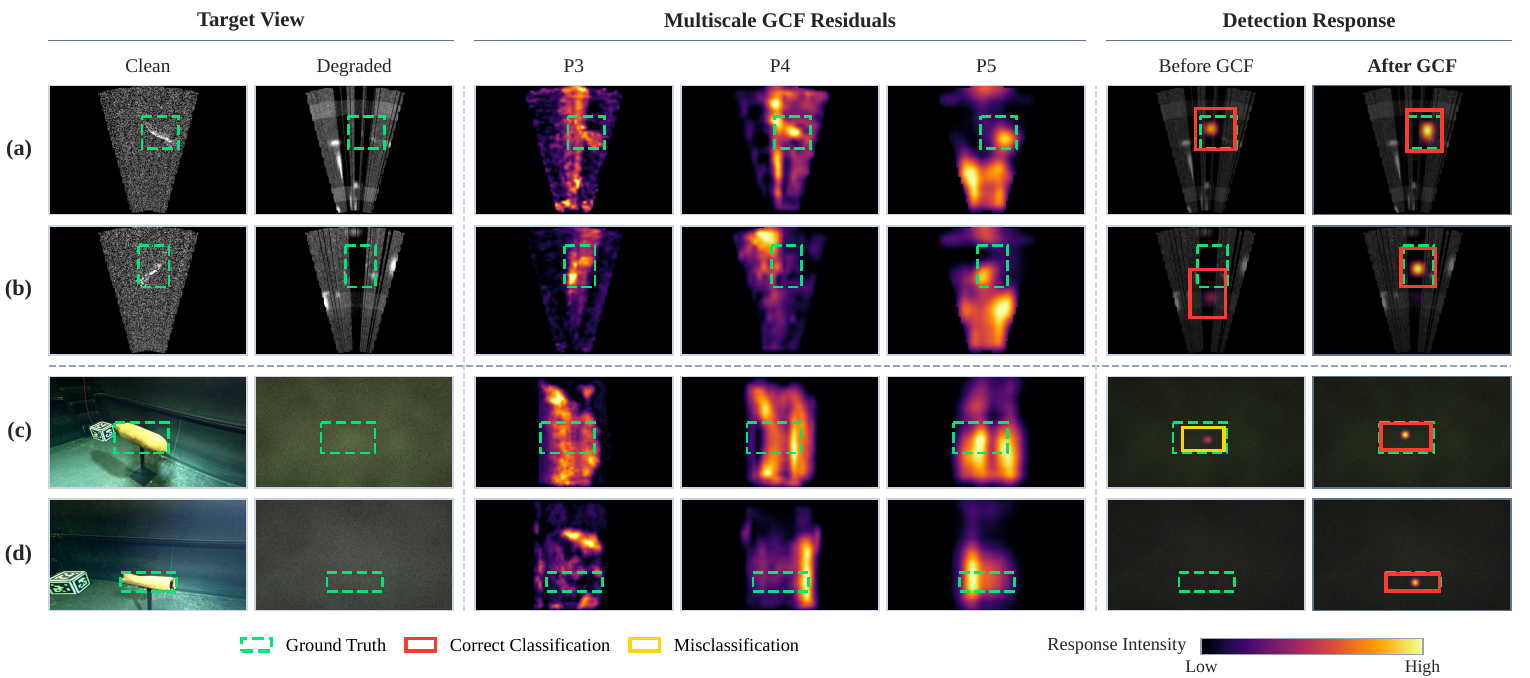}
\caption{Multiscale Geometry-Guided Cross-View Fusion (GCF) residuals from P3 to P5 and detection responses of \method\ before and after GCF on degraded sonar views in (a) and (b) and Level-3 RGB views in (c) and (d). Dashed green, solid red, and solid amber boxes denote ground truth, correct classifications, and misclassifications, respectively.}
\label{fig:feature_alignment}
\end{figure*}

Qualitative comparisons and visualizations in Figs.~\ref{fig:qualitative}--\ref{fig:failure_cases} use the default Ours-Y model. Fig.~\ref{fig:qualitative} compares it with six baselines under acoustic disturbances, Level-2 dual degradation, and Level-3 RGB.

Fig.~\ref{fig:qualitative}(a)--(c) illustrate sonar localization when acoustic echoes are weakened by shadowing or interrupted by beam dropout. In Fig.~\ref{fig:qualitative}(a), most baselines localize the bright reverberation streak instead of the target. Multipath clutter and beam dropout lead to shifted boxes or missed detections in Fig.~\ref{fig:qualitative}(b), while the baseline boxes shift rightward or extend beyond the target in Fig.~\ref{fig:qualitative}(c). \method\ predicts bounding boxes that closely match the ground truth, showing that paired optical cues stabilize sonar localization when echoes are weak or incomplete.

Fig.~\ref{fig:qualitative}(d) and (e) show sonar classification and localization under heavy acoustic noise and Level-2 dual degradation. In Fig.~\ref{fig:qualitative}(d), all six baselines misclassify the incendiary device. In Fig.~\ref{fig:qualitative}(e), both sonar-only detectors produce boxes that exclude the attenuated right end of the mortar. When fusing Level-2 RGB, AO-UOD predicts a box covering only the left segment, while ECISNet, C2Former, and ICAFusion produce vertical boxes over adjacent clutter. \method\ maintains correct classification and accurate localization, indicating that gated fusion suppresses degraded-modality interference while preserving discriminative cross-modal cues.

Fig.~\ref{fig:qualitative}(f)--(h) present Level-3 RGB across all three UXO classes with Level-1 sonar degradation. Both RGB-only detectors miss all three targets, while the multimodal baselines produce shifted or partial boxes. Several multimodal baselines also miss the mortar and incendiary targets, and AO-UOD misclassifies the latter. \method\ recovers correctly classified RGB bounding boxes that closely match the ground truth, showing that degraded acoustic cues support cross-view localization without visible optical contours. These examples corroborate the quantitative results on robustness to asymmetric degradation.

\subsection{Ablation Study}

\begin{table}[!t]
\centering
\caption{Ablation study of GCF on C-RGBS using \mbox{YOLO26-s}. Best results in each column are in \textcolor{rankred}{red}.}
\label{tab:ablation}
\scriptsize
\setlength{\tabcolsep}{1.2pt}
\renewcommand{\arraystretch}{1.14}
\begin{tabular*}{\columnwidth}{@{\extracolsep{\fill}}lrrrrrrr@{}}
\toprule
& \multicolumn{4}{c}{Degraded RGB (\%)$\uparrow$} & \multicolumn{3}{c}{Degraded Sonar (\%)$\uparrow$} \\
\cmidrule(lr){2-5}\cmidrule(l){6-8}
& \multicolumn{2}{c}{Mean} & \multicolumn{2}{c}{Lv.3} & \multicolumn{2}{c}{Mean} & \multicolumn{1}{c}{Lv.2} \\
\cmidrule(lr){2-3}\cmidrule(lr){4-5}\cmidrule(lr){6-7}\cmidrule(l){8-8}
Variant & AP & AP75 & AP & AP75 & AP & AP75 & AP \\
\midrule
\multicolumn{8}{l}{\textit{GCF Architecture}} \\
Feature concatenation & 73.34 & 76.27 & 17.45 & 12.22 & 72.19 & 78.52 & 68.04 \\
GCF w/o geometry guidance & 75.79 & 79.06 & 27.18 & 22.88 & 73.05 & 80.10 & 68.92 \\
GCF w/o gating & 77.22 & 80.43 & 33.16 & 29.16 & 73.54 & 80.01 & 70.06 \\
\midrule
\multicolumn{8}{l}{\textit{Fusion Module Replacement (Identical Polar + SGR)}} \\
AO-UOD & 75.12 & 78.31 & 20.18 & 15.90 & 70.69 & 77.32 & 65.63 \\
ECISNet & 74.50 & 76.74 & 21.35 & 13.79 & 72.03 & 79.09 & 67.87 \\
CMX & 73.70 & 76.48 & 18.10 & 13.68 & 71.28 & 77.51 & 66.56 \\
C2Former & 73.52 & 76.03 & 16.92 & 10.36 & 72.34 & 79.21 & 68.10 \\
ICAFusion & 73.81 & 75.78 & 21.07 & 13.23 & 72.98 & 79.54 & 68.33 \\
\midrule
\multicolumn{8}{l}{\textit{Auxiliary Losses}} \\
w/o all aux. losses & 77.96 & 80.17 & \rankone{36.32} & 28.95 & 72.70 & 79.22 & 68.66 \\
w/o $\mathcal{L}_{\mathrm{corr}}$ & 76.94 & 79.69 & 27.85 & 23.66 & 71.89 & 79.23 & 67.87 \\
w/o $\mathcal{L}_{\mathrm{mask}}$ & 77.66 & 81.31 & 34.16 & 31.55 & 73.00 & 79.13 & 69.40 \\
w/o $\mathcal{L}_{\mathrm{rel}}$ & 76.38 & 79.09 & 29.94 & 23.54 & 73.62 & \rankone{80.90} & 70.11 \\
\midrule
\textbf{Ours-Y} & \rankone{78.13} & \rankone{81.76} & 34.80 & \rankone{33.25} & \rankone{73.79} & 79.88 & \rankone{70.32} \\
\bottomrule
\end{tabular*}
\end{table}

\textbf{GCF architecture.}
The top block of Table~\ref{tab:ablation} ablates the alignment and gating design of GCF. Replacing feature concatenation with GCF without geometry guidance raises Lv.3 RGB AP from 17.45\% to 27.18\% under detection loss alone, and enabling nominal perspective--polar projection further reaches 36.32\% without auxiliary losses. Removing dual-level gating from Ours-Y reduces Lv.3 RGB AP75 by 4.09 points and mean degraded RGB AP by 0.91 points, confirming that discrepancy-aware gating suppresses degraded-modality interference while preserving high-IoU localization.

\begin{table}[!t]
\centering
\caption{Native polar encoding and SGR ablation on C-RGBS sonar detection. Best results per detector are in \textcolor{rankred}{red}.}
\label{tab:sgr}
\scriptsize
\setlength{\tabcolsep}{0.7pt}
\renewcommand{\arraystretch}{1.14}
\begin{tabular*}{\columnwidth}{@{\extracolsep{\fill}}llrrrrr@{}}
\toprule
& & & \multicolumn{1}{c}{Clean (\%)$\uparrow$} & \multicolumn{3}{c}{Degraded (\%)$\uparrow$} \\
\cmidrule(lr){4-4}\cmidrule(l){5-7}
& & & & \multicolumn{2}{c}{Mean} & \multicolumn{1}{c}{Lv.2} \\
\cmidrule(lr){5-6}\cmidrule(l){7-7}
Detector & Input & GFLOPs$\downarrow$ & AP & AP & AP75 & AP \\
\midrule
\multirow{3}{*}{YOLO26-s} & Cartesian & 22.44 & 72.84 & 68.70 & 77.35 & 63.09 \\
 & Polar + SGR (after neck) & \rankone{10.93} & 70.11 & 66.36 & 75.13 & 62.03 \\
 & \textbf{Polar + SGR} & 15.16 & \rankone{74.53} & \rankone{70.57} & \rankone{77.53} & \rankone{65.37} \\
\midrule
\multirow{2}{*}{RT-DETR-l} & Cartesian & 109.19 & 72.82 & 67.41 & 75.75 & 61.01 \\
 & \textbf{Polar + SGR} & \rankone{80.71} & \rankone{78.53} & \rankone{73.96} & \rankone{80.91} & \rankone{68.01} \\
\bottomrule
\end{tabular*}
\end{table}

\begin{table}[!t]
\centering
\caption{Extrinsic drift evaluation of \method\ on Level-3 RGB paired with clean sonar. Best results per drift level are in \textcolor{rankred}{red}.}
\label{tab:calibration}
\scriptsize
\setlength{\tabcolsep}{1.8pt}
\renewcommand{\arraystretch}{1.15}
\begin{tabular*}{\columnwidth}{@{\extracolsep{\fill}}lrrrrr@{}}
\toprule
& \multicolumn{5}{c}{Level-3 RGB AP (\%)$\uparrow$ under $\pm$ Drift} \\
\cmidrule(l){2-6}
Variant & $0^\circ$, 0~cm & $1^\circ$, 2~cm & $2^\circ$, 5~cm & $3^\circ$, 8~cm & $5^\circ$, 12~cm \\
\midrule
w/o Offsets & 25.60 & 25.77 & 25.87 & 25.72 & 25.45 \\
\textbf{Ours-Y} & \rankone{34.92} & \rankone{34.99} & \rankone{34.11} & \rankone{32.95} & \rankone{31.03} \\
\midrule
$\Delta\uparrow$ & +9.32 & +9.22 & +8.24 & +7.23 & +5.58 \\
\bottomrule
\end{tabular*}
\end{table}

\textbf{Fusion module replacement.}
The middle block of Table~\ref{tab:ablation} compares GCF against the five same-backbone fusion baselines under identical native polar encoding and SGR. Relative to their Cartesian versions in Table~\ref{tab:comparison}, native polar encoding and SGR raise Lv.2 Sonar AP on ECISNet, CMX, C2Former, and ICAFusion by 0.41--3.09 points, confirming the benefit of polar sonar encoding. However, Lv.3 RGB AP decreases for these four baselines, with C2Former dropping from 27.29\% to 16.92\%. The perspective--polar coordinate mismatch makes feature-based alignment more difficult. GCF uses nominal extrinsics to guide cross-view alignment and surpasses the strongest fusion baselines by 17.35 points in Lv.3 RGB AP75 and 1.99 points in Lv.2 Sonar AP.

\textbf{Auxiliary losses.}
The lower block of Table~\ref{tab:ablation} evaluates the three training-only auxiliary losses. Without auxiliary losses or 3D target models, GCF trained with standard box annotations alone already achieves 77.96\% mean degraded RGB AP, 36.32\% Lv.3 RGB AP, 28.95\% Lv.3 RGB AP75, and 68.66\% Lv.2 Sonar AP, surpassing all eleven external baselines in Table~\ref{tab:comparison} on these metrics under identical box supervision. This confirms that the primary gain stems from native polar encoding and geometry-guided alignment, and that \method\ trains directly on standard box annotations when such models are unavailable. Adding all three auxiliary losses at zero inference cost tightens high-IoU localization and improves accuracy under heavy sonar degradation, raising Lv.3 RGB AP75 by 4.30 points and Lv.2 Sonar AP by 1.66 points with a 1.52-point trade-off in Lv.3 RGB AP. Individually, removing $\mathcal{L}_{\mathrm{corr}}$ reduces Lv.3 RGB AP75 by 9.59 points and Lv.2 Sonar AP by 2.45 points, showing that correspondence supervision constrains deformable sampling across views. Full-body polar masks help preserve target extents under acoustic shadowing, with all seven metrics decreasing when $\mathcal{L}_{\mathrm{mask}}$ is removed. Removing $\mathcal{L}_{\mathrm{rel}}$ reduces Lv.3 RGB AP75 by 9.71 points while leaving mean degraded Sonar AP nearly unchanged despite a 1.02-point higher AP75, showing that dropout-based reliability regularization stabilizes sonar-to-RGB transfer when optical contours are absent. Because these auxiliary terms interact during joint training, removing $\mathcal{L}_{\mathrm{corr}}$ or $\mathcal{L}_{\mathrm{rel}}$ alone yields lower Lv.3 RGB AP75 than omitting all auxiliary losses, whereas removing all three preserves stable optimization.

\textbf{Coordinate-domain conversion and cross-detector generalization.}
Table~\ref{tab:sgr} compares Cartesian sonar inputs with native polar encoding and SGR across \mbox{YOLO26-s} and \mbox{RT-DETR-l}. Relative to Cartesian inputs, placing SGR before the neck, corresponding to Ours-Y (Sonar) and Ours-R (Sonar) in Table~\ref{tab:complexity}, reduces sonar GFLOPs by 32.4\% on \mbox{YOLO26-s} and 26.1\% on \mbox{RT-DETR-l}, while increasing mean degraded Sonar AP by 1.87 and 6.55 points, respectively. Moving SGR after the neck on \mbox{YOLO26-s} reduces computation further but lowers mean degraded Sonar AP by 4.21 points relative to placing SGR before the neck. Performing multiscale feature aggregation in polar space forces the neck to mix features whose angular object width varies with slant range, whereas SGR restores uniform Cartesian scales before multiscale fusion. In \mbox{RT-DETR-l}, the convolutional backbone extracts polar features, and SGR restores Cartesian geometry and suppresses exterior regions before self-attention in the hybrid encoder. Under identical polar encoding, SGR, and dual-stream fine-tuning on \mbox{RT-DETR-l}, Ours-R in Table~\ref{tab:comparison} also outperforms controlled unfused and CMX baselines, exceeding the unfused dual-stream baseline by 8.32 points in mean degraded RGB AP, 32.27 points in Lv.3 RGB AP75, and 1.69 points in Lv.2 Sonar AP, and surpassing CMX by 3.16, 15.17, and 0.48 points on the same metrics.

\textbf{Deformable offsets under extrinsic drift.}
Table~\ref{tab:calibration} evaluates Ours-Y on Level-3 RGB paired with clean sonar under test-time 3-axis extrinsic drift up to $\pm 5^\circ$ and $\pm 12$~cm with and without learned offsets, using deterministic symmetric rotations and translations equally split across all three axes and averaged over opposite signs. Under Level-3 RGB, localization relies on cross-view projection, and removing offsets at test time reduces AP by 9.32 points even without added drift. Whereas the zero-offset baseline remains near a coarse 25.45\%--25.87\% level across drift magnitudes, Ours-Y maintains a 5.58--9.32-point margin at every drift level and still exceeds the unperturbed zero-offset baseline by 5.43 points at maximum drift.

\subsection{Feature Visualization}
Fig.~\ref{fig:mechanism} visualizes the polar mask completion, cross-view alignment, and gating behavior of \method\ on $0^\circ$-roll and shadowed $90^\circ$-roll 120-mm mortar frames. In the left column, the post-fusion polar mask extends beyond the visible bright echo strip to track the ground-truth body contour, indicating that aligned RGB features supplement shadowed target regions in native polar space. In the middle column, deformable offsets shift nominal elevation reference points toward the mortar surface, while learned attention weights emphasize sampling points on the target body and suppress background water candidates. In the right column, positive sonar-to-RGB gate increases from clean to Level-3 RGB concentrate inside the ground-truth box of the invisible target while remaining near zero on the surrounding background, showing how localized channel--spatial gating focuses cross-modal transfer on target regions when optical contours are lost.

Fig.~\ref{fig:feature_alignment} shows the multiscale GCF residuals from P3 to P5 alongside the detection responses of \method\ before and after GCF across two degraded sonar and two Level-3 RGB scenarios. On the degraded sonar frames in Fig.~\ref{fig:feature_alignment}(a) and (b), GCF injects aligned RGB features in native polar space before SGR maps them onto the Cartesian grid. Fine P3 residuals highlight the shadowed mortar in (a) and the beam-dropout gap in (b), while P4 and P5 consolidate broader region-level activations over the target. Comparing responses before and after GCF shows that this multiscale update corrects the leftward-shifted prediction in (a) and suppresses the lower multipath clutter response in (b), aligning both detections with the ground-truth boxes. Under Level-3 RGB in Fig.~\ref{fig:feature_alignment}(c) and (d), GCF restricts sonar-to-RGB transfer to the projected overlapping sonar frustum, where residuals progress from finer frustum-level patterns at P3 and P4 to target-centered activations over the invisible targets at P5. Before GCF residual injection, the RGB branch produces a weak, misclassified response on the 100-lb bomb in (c) and misses the 30-lb incendiary device in (d). After GCF, \method\ produces focused detection peaks centered inside both ground-truth boxes with correct classification, visually corroborating the ablation gains in Table~\ref{tab:ablation}.

\begin{figure}[!htbp]
\centering
\includegraphics[width=\columnwidth]{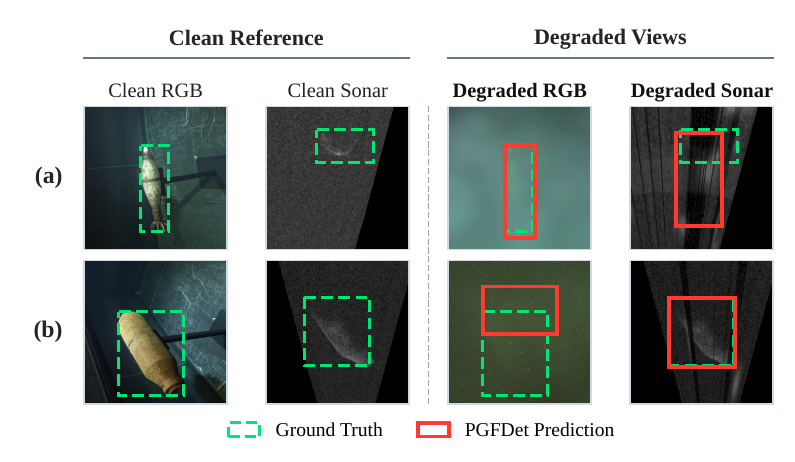}
\caption{Failure cases of \method\ on C-RGBS. Dashed green and solid red boxes denote ground truth and predictions, respectively. (a) Sonar localization error under heavy reverberation and Level-2 turbidity. (b) RGB localization error under Level-3 RGB and beam dropout.}
\label{fig:failure_cases}
\end{figure}

\subsection{Failure Cases}
Although \method\ improves bidirectional detection across C-RGBS, Fig.~\ref{fig:failure_cases} presents two extreme single-frame scenarios where localization errors remain. In Fig.~\ref{fig:failure_cases}(a), the RGB branch still localizes the mortar under Level-2 turbidity, but heavily reduced optical contrast weakens RGB-to-sonar guidance. Meanwhile, strong $90^\circ$-roll reverberation and beam dropout extend bright acoustic clutter below the mortar body, causing the predicted sonar box to expand downward along the reverberation band. In Fig.~\ref{fig:failure_cases}(b), the sonar branch still localizes the 100-lb bomb despite $90^\circ$-roll beam dropout truncating its upper echo, whereas Level-3 RGB removes visible contours and leaves single-frame elevation geometry ambiguous, shifting the predicted RGB box upward. In both cases, extreme dual degradation leaves insufficient cross-view cues to constrain the severely degraded view, reflecting the physical limits of single-frame sensing and motivating multi-frame temporal fusion in future work.

\section{Conclusion}
We presented \method, an underwater RGB--sonar detector built on raw polar sonar arrays and geometry-guided cross-view fusion, and established the C-RGBS benchmark. By performing bidirectional alignment and gated fusion in native coordinates via GCF and applying feature-level SGR after fusion, \method\ preserves native polar geometry during cross-view interaction while restoring uniform Cartesian scales for multiscale detection. Experiments on C-RGBS confirm consistent gains over existing baselines across different detector architectures under degraded conditions, including unseen Level-3 RGB, and Ours-Y maintains higher accuracy under extrinsic drift. Future work will explore multi-frame temporal fusion for extreme dual degradation and extend evaluation to open-water datasets.

\IEEEtriggeratref{27}
\bibliographystyle{IEEEtran}
\bibliography{references}
\end{document}